\documentclass[conference]{IEEEtran}
\usepackage{times}
\usepackage{amsmath,amssymb}
\usepackage{graphicx,booktabs,array,multicol,etoolbox,balance}
\raggedcolumns
\usepackage[small]{caption}
\usepackage[numbers,sort&compress]{natbib}
\usepackage[bookmarks=true]{hyperref}
\usepackage{todonotes}
\usepackage{xcolor}
\usepackage[linesnumbered,ruled,vlined,algo2e]{algorithm2e}
\newcommand{\methodname}{\texttt{EdgeRunner}}
\hypersetup{pdftitle={Targeted Reinforcement Learning via Agentic Programmatic Exploration},pdfauthor={Bowen Li, Ziyong Ma, Matteo Merler, Yichao Liang, Yifan Lin, Qianwei Wang, Sebastian Scherer, Ruwan Wickramarachchi, Jonathan Francis, Tom Silver},pdfsubject={Hybrid skill synthesis},pdfkeywords={robotics, coding agents, deep RL}}
\newcounter{RNum}

\newcommand{\fref}[1]{Figure~\ref{#1}}

\newcommand{\tref}[1]{Table~\ref{#1}}

\newcommand{\myparagraph}[1]{\noindent\textbf{#1}~}

\newcommand{\widepage}{\clearpage\nobalance\onecolumn\noindent\begin{minipage}{\textwidth}}
\newcommand{\widepageend}{\end{minipage}}

\title{Targeted Reinforcement Learning via Agentic Programmatic Exploration}
\definecolor{authorpurple}{rgb}{0.288,0.1196,0.7}
\newcommand{\authorhref}[3]{\href{#1}{\textcolor{authorpurple}{#2}}\textsuperscript{#3}}
\newcommand{\affiliation}[3]{\textsuperscript{#1}\href{#2}{#3}}
\author{\normalfont
  \authorhref{https://jaraxxus-me.github.io/}{Bowen Li}{1,7},\,
  \authorhref{https://ziyongma.github.io/}{Ziyong Ma}{1},\,
  \authorhref{https://merlerm.github.io/}{Matteo Merler}{2,3},\,
  \authorhref{https://yichao-liang.github.io/}{Yichao Liang}{4},\,
  \authorhref{https://www.yifanl.com/}{Yifan Lin}{1,5}\\[-1pt]
  \authorhref{https://weiqianwang123.github.io/}{Qianwei Wang}{6},\,
  \authorhref{https://www.ri.cmu.edu/ri-faculty/sebastian-scherer/}{Sebastian Scherer}{1},\,
  \authorhref{https://ruwantw.github.io/}{Ruwan Wickramarachchi}{7},\,
  \authorhref{https://jonfranc.com}{Jonathan Francis}{1,7},\,
  \authorhref{https://tomsilver.github.io/}{Tom Silver}{6}\\[3pt]
  \affiliation{1}{https://www.cmu.edu/}{Carnegie Mellon University},\quad
  \affiliation{2}{https://www.fbk.eu/}{Fondazione Bruno Kessler},\quad
  \affiliation{3}{https://tuebingen.ai/}{T\"ubingen AI Center, University of T\"ubingen}\\
  \affiliation{4}{https://www.cam.ac.uk/}{University of Cambridge},\quad
  \affiliation{5}{https://www.utoronto.ca/}{University of Toronto},\quad
  \affiliation{6}{https://www.princeton.edu/}{Princeton University},\quad
  \affiliation{7}{https://www.bosch.com/}{Bosch Center for AI}}
\makeatletter
\apptocmd\@maketitle{\overview\par}{}{}
\makeatother
\newcommand{\overview}{%
\centering\noindent
\includegraphics[width=\textwidth]{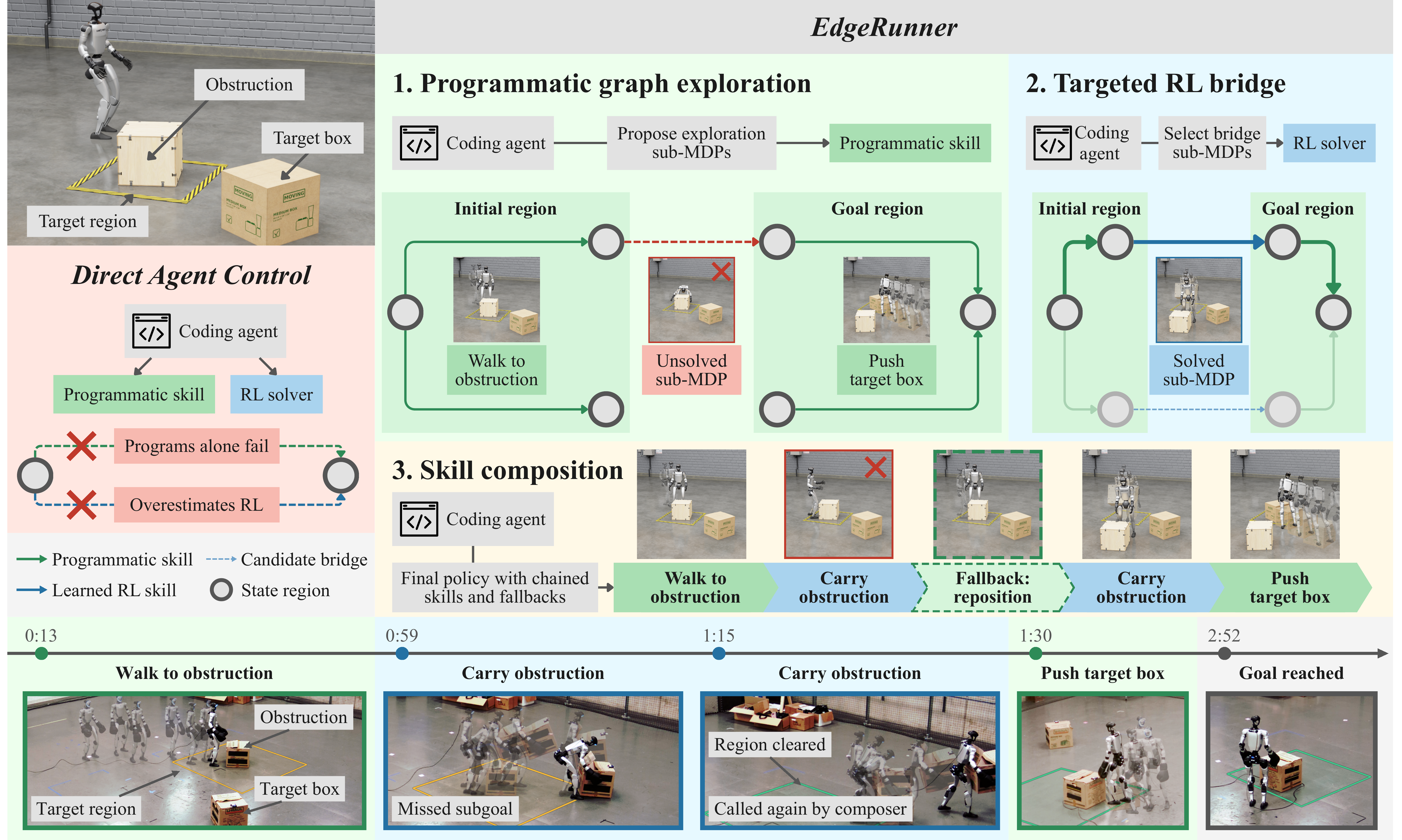}
\captionof{figure}{\textbf{Overview of \methodname.} Top left: given a long-horizon task, a coding agent with direct access to programmatic skills and a deep RL solver either fails with programs alone or overestimates RL. Top right: \methodname\ (1) grows a graph from the initial and goal regions by proposing sub-MDPs and solving them with programmatic skills, (2) ranks the bridge sub-MDPs and trains deep RL policies, and (3) composes both into a single policy, adding programmatic fallbacks to reset when a learned skill fails. Bottom: we demonstrate sim-to-real transfer of \methodname\ on a real Unitree G1.}
\label{fig:overview}
\par\vspace{-10pt}}

\begin{document}
\maketitle
\begingroup
\renewcommand{\thefootnote}{}
\footnotetext{Bowen Li completed part of this work as a research intern at the Bosch Center for AI in Pittsburgh.
  Correspondence to Bowen Li (\href{mailto:bowenli2@andrew.cmu.edu}{\nolinkurl{bowenli2@andrew.cmu.edu}}) and Tom Silver (\href{mailto:tsilver@princeton.edu}{\nolinkurl{tsilver@princeton.edu}}).}
\endgroup
\setcounter{figure}{1}
\begin{abstract}
Long-horizon robot tasks demand diverse skills. 
Equipping LLM-based coding agents with deep reinforcement learning (RL) could enable hybrid skill libraries that combine modular programs with end-to-end learned policies. 
However, we observe that agents can overestimate the effectiveness and necessity of RL, invoking it prematurely for overly difficult or trivial tasks, resulting in prolonged training. 
We present \methodname, an agentic system that uses programmatic exploration to inform task decomposition and RL allocation. 
Our key insight is that synthesizing and testing programmatic skills reveals task structure that helps agents revise their initial judgments before committing to RL. 
\methodname\ first constructs a graph of candidate sub-MDPs through programmatic exploration. 
If no complete solution emerges within budget, the agent ranks unresolved gaps and generates RL training environments to learn end-to-end bridge policies. 
The resulting skills are composed to execute the full task. 
We evaluate \methodname\ on two simulated tasks across a tabletop arm and a Unitree G1 humanoid, where it achieves performance comparable to or better than that achieved by a human expert.
Our experiments show that programmatic exploration guides agents toward targeted RL subproblems. 
We further demonstrate sim-to-real transfer of the learned skills in a long-horizon whole-body loco-manipulation task.
Project website: \url{https://jaraxxus-me.github.io/EdgeRunner/}.
\end{abstract}

\section{Introduction}

Bridging classical robotics and deep reinforcement learning (RL) requires deciding where structured control ends and end-to-end policy learning must begin.
Within a single long-horizon episode, reaching an object may demand precise motion planning through clutter, while manipulating it requires sustained rapid feedback under contact~\cite{li2026recover,liu2025slap}.
Integrated motion planners and controllers can solve the former with existing modules~\cite{sundaralingam2026curobov2,luo2026sonic}, whereas data-driven end-to-end policies handle the latter~\cite{yin2026omnireset,wang2026hmi}—yet automating where to draw the boundary between them remains an open challenge.

LLM-based coding agents can automate skill definitions by composing perception, planning, and control into executable programs and revising them using execution feedback~\cite{lu2026aspire,chen2026gap,agentic_tamp}.
Their ability to synthesize skills depends on the available components, which could be limited in contact-rich or whole-body scenarios. 
Supplying deep RL as a tool can fill some of these gaps by learning end-to-end policies~\cite{xiao2026enpire}. 
In our experiments, however, agents given access to RL often assign it to either overly difficult or trivial problems before testing which parts their existing primitives can already address. 
This choice can waste policy training resources, hurting the overall problem solving efficiency and robustness.

\myparagraph{Research Question:} How can we improve coding agents' decisions about which parts of a task to assign to deep RL?
\myparagraph{Hypothesis:} Programmatic skill development provides both partial solutions and execution evidence that helps agents make better decisions about RL subproblems.

To test this hypothesis, we introduce \methodname{}, an agentic system that builds a skill graph~\cite{bagaria2025im-dsg} through programmatic exploration. 
As shown in \fref{fig:overview}, a coding agent proposes exploration sub-MDPs within the original task and attempts to solve them by synthesizing programmatic skills. 
The resulting graph represents state regions as nodes and records successful skills as edges. 
Even when programmatic exploration does not produce a complete solution, the unsuccessful attempt history provides useful hints about candidate sub-MDPs for deep RL.
If no complete solution emerges within budget, the agent then ranks candidate bridges between nodes from the initial and goal regions, and generates RL training environments for the selected bridge sub-MDPs.
Once a solution is established, the agent refines the library to reduce redundancy and supply recovery behaviors upon failures.
Programmatic exploration thus supplies both executable skills and evidence for allocating subsequent RL.

We evaluate \methodname{} on two simulated long-horizon manipulation tasks, one with a UR arm equipped with a Robotiq gripper and one with a Unitree G1 humanoid. 
Compared with an agent that allocates RL directly~\cite{xiao2026enpire}, \methodname{} identifies reachable intermediate regions and uses them to define more focused RL subproblems.
The resulting solutions achieve task performance comparable to or better than solutions using manually defined sub-MDPs. 
We also demonstrate sim-to-real transfer of the hybrid skill library on a long-horizon whole-body loco-manipulation task with the Unitree G1.
Together, these results demonstrate execution-grounded programmatic exploration as a principled mechanism for integrating deep RL into agentic robotic skill synthesis.%
\section{Related Work}
LLM-based coding agents can synthesize robot behaviors
by composing perception, planning, and control
primitives~\cite{fu2026capx,lu2026aspire}.
Deep RL complements program synthesis by acquiring end-to-end behaviors~\cite{yin2026omnireset,wang2026hmi}.
Prior work integrates RL with planning to learn
recovery skills~\cite{li2026recover} or discover
shortcuts through an existing abstract planning
graph~\cite{liu2025slap}.
Deep skill graphs~\cite{bagaria2025im-dsg}
also organize RL skills and state abstractions
into models that support planning.
These approaches motivate our graph representation
and the use of RL to extend an existing skill repertoire.
Closest to our work, ENPIRE~\cite{xiao2026enpire} integrates neural policy learning with agentic programmatic skill synthesis.
However, we observe that when deep RL becomes computationally expensive, direct agent control~\cite{xiao2026enpire} could overestimate the capability of deep RL, allocating overly hard or unnecessary subproblems to end-to-end policies.
Our focus is how to better inform coding agents' decisions about which subproblems to address with deep RL for learning efficiency.%
\section{Problem Setting and Background}
\label{sec:problem}
\myparagraph{Task Formulation.}
We consider fully observable, finite-horizon, goal-directed
Markov decision processes (MDPs)~\cite{liu2025slap,li2026recover,agentic_tamp}.
Each task is specified by a description $d$ and an MDP
$\mathcal{M} =
\langle \mathcal{S}, \mathcal{A}, P,
v^\mathrm{init}, v^\mathrm{goal}, H \rangle$,
where $\mathcal{S}$ and $\mathcal{A}$ are the state and action
spaces, $P$ is the transition dynamics, and $H$ is the episode
horizon.
The initial and goal regions,
$v^\mathrm{init}, v^\mathrm{goal} \subseteq \mathcal{S}$,
are defined by programmatic classifiers~\cite{xiao2026enpire}.
An episode begins by sampling an initial state uniformly from the initial
state region, $s_0 \sim \operatorname{Unif}(v^\mathrm{init})$.
The agent receives a reward of $+1$ upon first reaching
$v^\mathrm{goal}$ within $H$ steps, with zero reward otherwise.
In the humanoid obstruction task
(\fref{fig:overview}), initial configurations vary across the two boxes, the target region, and the robot.
The solution to $\mathcal{M}$ must generate whole-body control commands that drive the robot to clear the target region and then place the target box within it.

\myparagraph{Learning and Evaluation Protocol.}
We study how LLM-based coding agents can combine
programmatic primitives~\cite{fu2026capx}
and deep RL~\cite{yin2026omnireset,wang2026hmi}
to solve these tasks under finite computational budgets.
During learning, tasks are instantiated in a physics
simulator~\cite{mittal2025isaac},
providing the following
access~\cite{agentic_tamp}:

\noindent\emph{Simulator interaction.}
\texttt{reset} samples $s_0 \sim \operatorname{Unif}(v^\mathrm{init})$,
and \texttt{step} applies $a_t$ and returns
$s_{t+1} \sim P(\cdot \mid s_t, a_t)$.

\noindent\emph{Simulator source access.}
Agents can inspect the simulator
implementation to interpret task semantics and define sub-MDPs using the simulator.
In practice, constructing the simulator via Real2Sim~\cite{ranawaka2026simfoundry} is complementary to our work.

Learning is subject to finite budgets on output-token
cost and wall-clock time.
After learning, solutions are frozen and executed without
further learning or LLM calls~\cite{agentic_tamp,chen2026gap}.
We evaluate them in a different physics
simulator~\cite{todorov2012mujoco} or on the physical robot
to assess transfer beyond the learning simulator.
We report task success alongside learning and execution
efficiency.
In practice, we use Isaac Lab~\cite{mittal2025isaac} during learning and MuJoCo~\cite{todorov2012mujoco} during evaluation.

\myparagraph{Skills and Hybrid Representations.}
Skills provide temporal abstractions for solving
long-horizon tasks.
A skill $\sigma$ consists of an initiation set,
a termination condition, and a
policy~\cite{sutton1999between}.
Its policy selects actions during execution, while its
initiation set and termination condition specify when
the skill can begin and when control returns to the high-level planner.
We consider two complementary policy representations:
programs that compose existing
modules~\cite{lu2026aspire,han2026graspgen,luo2026sonic,carion2026sam}
and neural feedback policies trained with deep
RL~\cite{li2026recover,liu2025slap,wang2026hmi,yin2026omnireset}.
Programmatic skills may themselves invoke learned
components, such as perception models or motion-tracking
controllers.
For example, in \fref{fig:overview}, a programmatic
navigation or pushing skill can use
perception~\cite{carion2026sam} to estimate object
configurations, motion planning~\cite{sundaralingam2026curobov2}
and inverse kinematics to generate whole-body reference
trajectories, and a motion-tracking
controller~\cite{luo2026sonic} to produce joint-level
PD targets.
Contact-rich whole-body skills, such as lifting and
carrying a heavy box, can instead use neural policies
trained through deep RL~\cite{wang2026hmi}.

A hybrid skill library thus combines programmatic composition with learned end-to-end behavior.
We next introduce \methodname{}, which efficiently constructs the hybrid skill library by combining deep RL and agentic program synthesis.

\begin{algorithm2e}[!t]
    \caption{\methodname}
    \label{alg:edgerunner_algo}
    \DontPrintSemicolon
    \KwIn{MDP $\mathcal{M}$, task description $d$, coding agent
    $\mathrm{Agent}$, programmatic tools $\mathcal{T}$,
    deep RL solver $\mathrm{RL}$, exploration budget $\tau^\mathrm{exp}$}
    \KwOut{Hybrid skill library and high-level planner}
    \BlankLine

    $\mathcal{V}^\mathrm{init}\leftarrow\{v^\mathrm{init}\}$,
    $\mathcal{V}^\mathrm{goal}\leftarrow\{v^\mathrm{goal}\}$\;
    $\mathcal{G}\leftarrow
    (\mathcal{V}^\mathrm{init}\cup\mathcal{V}^\mathrm{goal},\varnothing)$\;

    \BlankLine
    \tcp{Programmatic graph exploration}
    $i\leftarrow 0$\;
    \While{
        $\mathrm{BudgetLeft}(\tau^\mathrm{exp})$
        \textbf{and}
        $\neg\mathrm{HasPath}(\mathcal{G},
        v^\mathrm{init},v^\mathrm{goal})$
    }{
        $i\leftarrow i+1$\;
        $(v_i,v_i^\mathrm{source},v_i^\mathrm{target})\leftarrow
        \mathrm{Agent}(\mathit{propose},\mathcal{G})$\;
        
        $(\sigma_i,\mathrm{ok})\leftarrow
        \mathrm{Agent}(\mathit{write},
        \mathcal{M},v_i^\mathrm{source},
        v_i^\mathrm{target},\mathcal{T})$\;
        
        \If{$\mathrm{ok}$}{
            \lIf{$v_i^\mathrm{source}\in\mathcal{V}^\mathrm{init}$}{
                $\mathcal{V}^\mathrm{init}\leftarrow
                \mathcal{V}^\mathrm{init}\cup\{v_i\}$
            }
            \lIf{$v_i^\mathrm{target}\in\mathcal{V}^\mathrm{goal}$}{
                $\mathcal{V}^\mathrm{goal}\leftarrow
                \mathcal{V}^\mathrm{goal}\cup\{v_i\}$
            }
            $\mathcal{V}\leftarrow\mathcal{V}\cup\{v_i\}$\;
            $\mathcal{E}\leftarrow\mathcal{E}\cup
            \{(v_i^\mathrm{source},v_i^\mathrm{target},\sigma_i)\}$\;
        }
    }

    \BlankLine
    \tcp{Targeted RL bridge}
    \If{$\neg\mathrm{HasPath}(\mathcal{G},
        v^\mathrm{init},v^\mathrm{goal})$}{
        $(\mathcal{M}_0,\mathcal{M}_1,\ldots)\leftarrow
        \mathrm{Agent}(\emph{rank},
        \mathcal{M},\mathcal{V}^\mathrm{init},
        \mathcal{V}^\mathrm{goal},\mathcal{G})$\;
    
        \ForEach{$\mathcal{M}_j$}{
            $(e_j,\mathrm{ok})\leftarrow
            \mathrm{Agent}(\emph{train},
            \mathcal{M}_j,\mathrm{RL})$\;
    
            \If{$\mathrm{ok}$}{
                $\mathcal{E}\leftarrow\mathcal{E}\cup\{e_j\}$\;
                \textbf{break}\;
            }
        }
    }

    \BlankLine
    \tcp{Skill chaining and planning}
    \Return $\mathrm{Agent}(\emph{refactor},\mathcal{G})$\;
\end{algorithm2e}

\section{Methodology}
\label{sec:method}

\subsection{Overview}

\methodname{} uses programmatic skill synthesis~\cite{lu2026aspire} both to construct partial solutions to $\mathcal{M}$ and to identify subproblems for deep RL.
We organize these partial solutions and their execution evidence in an \textit{MDP graph}~\cite{bagaria2025im-dsg},
$\mathcal{G}=(\mathcal{V},\mathcal{E})$.
We slightly abuse notation and denote vertex $v\in\mathcal{V}$ as a state region $v\subseteq\mathcal{S}$, and each directed edge $e=(v,v',\sigma)\in\mathcal{E}$ associates a skill $\sigma$
with a tested transition from region $v$ to $v'$.
Initially, $\mathcal{V}_0=\{v^\mathrm{init},v^\mathrm{goal}\}$ and $\mathcal{E}_0=\varnothing$.
The objective is to connect $v^\mathrm{init}$ and $v^\mathrm{goal}$ through directed skill paths.

Learning proceeds in three stages.
First, programmatic exploration grows the graph, constructing
programmatic skill paths as partial solutions.
If no complete path emerges within the exploration budget,
the agent uses the graph and execution history to select
bridge sub-MDPs for deep RL training.
Finally, a composer agent refactors the resulting hybrid
library and generates a programmatic high-level planner
for evaluation-time execution.

\subsection{Programmatic Graph Exploration}

Programmatic exploration builds executable partial solutions
while assessing what subproblems remain unsolvable.
We grow the graph through bidirectional expansion inspired
by RRT-Connect~\cite{kuffner2000rrt}.
As shown in Algorithm~\ref{alg:edgerunner_algo}, we maintain
initial-side regions $\mathcal{V}^\mathrm{init}$ reachable
from $v^\mathrm{init}$ through directed skill paths, and
goal-side regions $\mathcal{V}^\mathrm{goal}$ from which
$v^\mathrm{goal}$ is reachable.
These paths form solution prefixes and suffixes, respectively.
Initially,
$\mathcal{V}_0^\mathrm{init}=\{v^\mathrm{init}\}$ and
$\mathcal{V}_0^\mathrm{goal}=\{v^\mathrm{goal}\}$.
At iteration $i$, the agent proposes a new region $v_i$
on either side and selects a frontier region on that side.
For initial-side expansion, the frontier is the source
and $v_i$ is the target; for goal-side expansion,
$v_i$ and the frontier switch their roles.
The resulting pair defines a sub-MDP
with the same $\mathcal{S}, \mathcal{A}, P, H$ as $\mathcal{M}$,
but with initial and goal regions
$v_i^\mathrm{source}$ and $v_i^\mathrm{target}$.

The agent attempts to solve the sub-MDP by composing
provided modules into a programmatic
skill $\sigma_i$~\cite{lu2026aspire}.
If the skill is successful, we add
$e_i=(v_i^\mathrm{source},v_i^\mathrm{target},\sigma_i)$
to the graph and $v_i$ to the corresponding side,
extending a solution prefix or suffix.
Unsuccessful attempts remain in the execution history
to guide subsequent proposals and revisions.
For example, the agent may propose an initial-side region
in which the humanoid stands near a box, ready to manipulate it.
It can then combine object detection, motion planning,
and motion tracking into a navigation skill that reaches
this region from the initial configurations while
avoiding obstacles.

Exploration ends when a directed initial-to-goal path
is found or the budget is exhausted.
If the task remains unsolved, the
execution history guides the selection of RL bridges.

\begin{table}[!t]
\caption{Results on BoxBlock across three coding models. Succ. denotes success rate (\%) and Time denotes learning time (h).}
\label{tab:boxblock-results}
\centering
\footnotesize
\setlength{\tabcolsep}{1pt}
\renewcommand{\arraystretch}{1.15}
\begin{tabular*}{\columnwidth}{@{\extracolsep{\fill}}l*{6}{c}@{}}
\toprule
& \multicolumn{2}{c}{GPT-6-Astra} & \multicolumn{2}{c}{GPT-6.1-Sol} & \multicolumn{2}{c}{Opus-5.5} \\
\cmidrule(lr){2-3}\cmidrule(lr){4-5}\cmidrule(lr){6-7}
Method & Succ. & Time (h)\,$\downarrow$ & Succ. & Time (h)\,$\downarrow$ & Succ. & Time (h)\,$\downarrow$ \\
\midrule
Graph-RL & 0.0 & 48.0 & 0.0 & 48.0 & 0.0 & 48.0 \\
Graph-RND & 7.7 & 48.0 & 0.0 & 48.0 & 0.0 & 48.0 \\
Pure Prog. & 17.0 & 3.9 & 0.0 & 10.0 & 0.0 & 7.2 \\
Direct Agent & 23.3 & 32.0 & 42.0 & 43.3 & 0.0 & 48.0 \\
Manual & 62.3 & 15.9 & 69.7 & 21.4 & 83.0 & 18.2 \\
\textbf{\methodname{}} & \textbf{72.0} & 30.1 & \textbf{73.3} & 30.0 & \textbf{83.7} & 27.3 \\
\bottomrule
\end{tabular*}
\par\medskip
\caption{Results on Obstruction across three coding models. Succ. denotes success rate (\%) and Time denotes learning time (h).}
\label{tab:obstruction-results}
\centering
\footnotesize
\setlength{\tabcolsep}{1pt}
\renewcommand{\arraystretch}{1.15}
\begin{tabular*}{\columnwidth}{@{\extracolsep{\fill}}l*{6}{c}@{}}
\toprule
& \multicolumn{2}{c}{GPT-6-Astra} & \multicolumn{2}{c}{GPT-6.1-Sol} & \multicolumn{2}{c}{Opus-5.5} \\
\cmidrule(lr){2-3}\cmidrule(lr){4-5}\cmidrule(lr){6-7}
Method & Succ. & Time (h)\,$\downarrow$ & Succ. & Time (h)\,$\downarrow$ & Succ. & Time (h)\,$\downarrow$ \\
\midrule
Graph-RL & 0.0 & 48.0 & 0.0 & 48.0 & 0.0 & 48.0 \\
Graph-RND & 0.0 & 48.0 & 0.0 & 48.0 & 6.0 & 35.9 \\
Pure Prog. & 0.0 & 5.6 & 0.0 & 11.2 & 1.0 & 8.2 \\
Direct Agent & 0.0 & 11.0 & 0.0 & 22.4 & 42.3 & 25.2 \\
Manual & 75.5 & 10.3 & 88.0 & 13.8 & 80.0 & 15.7 \\
\textbf{\methodname{}} & \textbf{79.7} & \textbf{7.0} & 87.3 & \textbf{12.0} & \textbf{98.3} & \textbf{15.4} \\
\bottomrule
\end{tabular*}
\end{table}

\subsection{Targeted RL Bridge}

The partial solutions established during exploration
reduce the remaining task to connecting initial-side
and goal-side regions. Some of these connections
require end-to-end behaviors beyond the available programmatic primitives.
\methodname{} addresses selected connections using
goal-conditioned deep RL
solvers~\cite{yin2026omnireset,wang2026hmi}.

The agent starts by ranking candidate bridges informed by the graph
and recorded programmatic trials.
For each selected pair, it then constructs
$\mathcal{M}_j=
\langle\mathcal{S},\mathcal{A},P,
v_j^\mathrm{source},v_j^\mathrm{target},H\rangle$,
where
$v_j^\mathrm{source}\in\mathcal{V}^\mathrm{init}$
and
$v_j^\mathrm{target}\in\mathcal{V}^\mathrm{goal}$.
The source-region sampler $\rho_{v_j^\mathrm{source}}$
defines the training distribution, and the target-region
classifier defines successful completion.
The coding agent implements each bridge sub-MDP as a learning
environment for large-scale GPU-parallel RL training,
yielding an end-to-end neural feedback controller.
For the humanoid example, we use hybrid motion
imitation~\cite{wang2026hmi}, with the agent also generating
the reference motions required by the subproblem.
The resulting controllers can perform behaviors such as
lifting and carrying a heavy box to a specified location.

The successfully learned bridge is added to $\mathcal{G}$,
connecting programmatic skill paths.
Once an initial-to-goal path is established,
the hybrid library passes to the composition stage.

\subsection{Skill Chaining and Planning}

\begin{figure}[!t]
    \centering
    \includegraphics[width=\columnwidth]{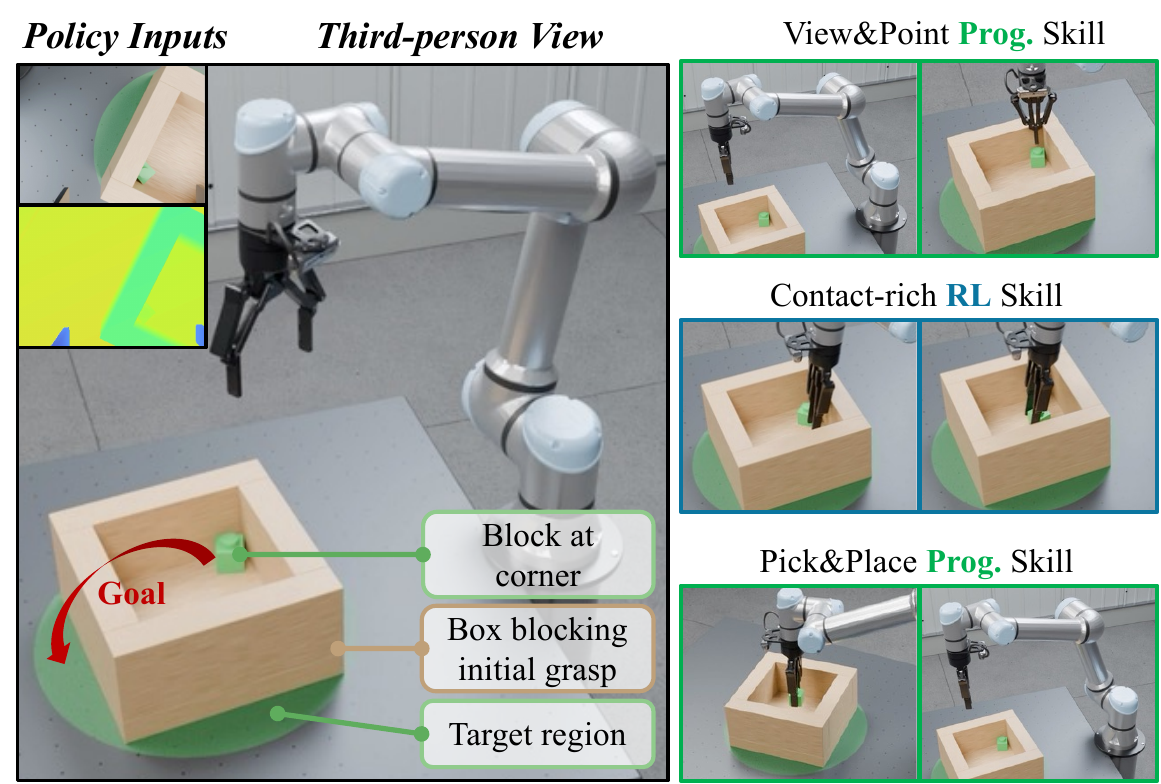}
    \caption{BoxBlock task setup with a UR arm equipped with a Robotiq gripper. The robot must retrieve a block from a box and place it in a designated region.}
    \label{fig:boxblock}
\end{figure}

A directed path through $\mathcal{G}$ provides a candidate
solution, but efficient and reliable execution requires
further refinement.
Exploration may produce fragmented small motion sequences with
unnecessary skill transitions, while individual skill
failures could compound over a long horizon.
A composer agent therefore refactors the hybrid library
and generates a programmatic high-level planner with
two objectives:

\noindent\emph{Compact execution.} Merge compatible skills while preserving the conditions needed for successful skill composition.
In the running example (\fref{fig:overview}), navigation and box pushing are merged into a continuous skill.

\noindent\emph{Failure recovery.} Stress test the skills, detect unsuccessful executions, and draft available recovery behaviors when feasible~\cite{li2026recover}.
\noindent In~\fref{fig:overview}, this can include fallback behaviors
and retries following whole-body manipulation failures.

The resulting planner and hybrid skill library constitute
the final solution to $\mathcal{M}$ and are frozen before
evaluation.

\section{Experiments}
\label{sec:experiments}

Our preliminary experiments investigate four questions:

\noindent\textbf{Q1:}
Can \methodname{} solve long-horizon tasks more
effectively and efficiently than existing approaches~\cite{lu2026aspire,xiao2026enpire}?

\noindent\textbf{Q2:}
Does programmatic exploration help agents identify
subproblems that are tractable and require RL?

\noindent\textbf{Q3:}
Where specifically does the composer agent help?

\noindent\textbf{Q4:}
Can the hybrid solutions transfer to the physical robot?

\begin{table}[!t]
    \centering
    \caption{RL subproblem results averaged over all runs. The step metric is normalized by the cost of the manual method.}
    \label{tab:rl-subproblems}
    \footnotesize
    \setlength{\tabcolsep}{1pt}
    \begin{tabular*}{\columnwidth}{@{\extracolsep{\fill}}lcccc@{}}
        \toprule
        & \multicolumn{2}{c}{BoxBlock} & \multicolumn{2}{c}{Obstruction} \\
        \cmidrule(lr){2-3}\cmidrule(lr){4-5}
        Method & Succ. $\uparrow$ & Steps $\downarrow$ & Succ. $\uparrow$ & Steps $\downarrow$ \\
        \midrule
        \textbf{\methodname{}} & \textbf{73.03} & $\mathbf{1.08}\boldsymbol{\times}$ & \textbf{91.23} & $\mathbf{0.43}\boldsymbol{\times}$ \\
        Direct Agent & 48.95 & $2.74\times$ & 84.30 & $1.38\times$ \\
        \bottomrule
    \end{tabular*}
\end{table}

\newsavebox{\realRobotResults}
\begin{lrbox}{\realRobotResults}
\begin{minipage}{\columnwidth}
\captionof{table}{Sim-to-real evaluation results.}
\label{tab:sim2real-results}
\centering
\footnotesize
\setlength{\tabcolsep}{1pt}
\renewcommand{\arraystretch}{1.15}
\begin{tabular*}{\columnwidth}{@{\extracolsep{\fill}}l*{11}{c}@{}}
\toprule
Method & Ep1 & Ep2 & Ep3 & Ep4 & Ep5 & Ep6 & Ep7 & Ep8 & Ep9 & Ep10 & Avg. \\
\midrule
Manual & 1.0 & 1.0 & 0.5 & 1.0 & 1.0 & 1.0 & 0.5 & 0.5 & 0.5 & 1.0 & 0.80 \\
EdgeRunner & 1.0 & 1.0 & 1.0 & 1.0 & 1.0 & 1.0 & 0.0 & 1.0 & 1.0 & 1.0 & 0.90 \\
\bottomrule
\end{tabular*}
\end{minipage}
\end{lrbox}

\subsection{Implementation Details}
\myparagraph{Hardware, Budgets, and Evaluation.}
All methods run on a compute node with eight NVIDIA H200 GPUs.
Real-world experiments use a Unitree G1 with active-marker
OptiTrack motion capture providing privileged state observations.
Each method receives a 48-hour learning budget and a token-cost budget equal to three times
the cost incurred by the manual approach.
For each task, we average results over three random seeds
and evaluate on $100$ unseen configurations.

\myparagraph{Tasks.}
We consider two tasks spanning non-prehensile tabletop
manipulation and humanoid loco-manipulation:

\noindent\emph{BoxBlock~\cite{li2026recover}.}
A UR arm with a Robotiq gripper must retrieve a block
from a box and place it in a designated region
(\fref{fig:boxblock}).
The block starts near a box corner, preventing a stable,
collision-free direct grasp.
We use OmniReset~\cite{yin2026omnireset} as the deep RL solver
and require the final policy to operate on wrist RGB-D observations.

\noindent\emph{Obstruction.}
A Unitree G1 must clear an obstruction box from a target region
and place a target box there.
The heavy obstruction requires lifting and carrying,
while the lighter target box can be pushed.
We use HMI~\cite{wang2026hmi} as the deep RL solver.
These preliminary experiments use privileged state observations
in both simulation and the real world.

\myparagraph{Evaluated Methods.}
We compare \methodname{} with the following methods
to assess the roles of programmatic synthesis,
graph construction, and RL allocation:

\noindent\emph{Pure Prog.}~\cite{lu2026aspire}.
Uses an agent to discover programmatic skills only, with the same skill composer agent after skill learning.

\noindent\emph{Direct Agent}~\cite{xiao2026enpire}.
Gives an agent access to both programmatic primitives
and the deep RL solver, then the agent directly controls skill synthesis and deep RL allocation.

\noindent\emph{Graph-RL}~\cite{bagaria2025im-dsg}.
Uses an agent to construct an MDP graph and solve
its subproblems only through deep RL.

\noindent\emph{Graph-RND}.
Mostly follows \methodname{} but replaces
informed bridge selection with random selection.

\noindent\emph{Manual}.
A human expert manually specifies sub-MDPs, assigns
each to programmatic skill synthesis or deep RL, and calls the same skill composer agent after skill learning.

\begin{table}[!t]
    \centering
    \usebox{\realRobotResults}
\end{table}

\subsection{Simulation Results}
\myparagraph{Empirical Results.}
As shown in \tref{tab:boxblock-results} and
\tref{tab:obstruction-results}, \methodname{} achieves the best
balance between task success and efficiency (\textbf{Q1}).
Pure Prog.~\cite{lu2026aspire} exhausts its token budget
without solving either task, struggling with contact-rich
and whole-body manipulation.
Graph-RL~\cite{bagaria2025im-dsg} and Graph-RND typically
exhaust their learning budgets before finding a complete
solution, reflecting the inefficiency of uninformed RL
on long-horizon tasks.
Direct Agent~\cite{xiao2026enpire} sometimes identifies
suitable RL subproblems but also allocates RL to unnecessary
pick-and-place or navigation subtasks.

\myparagraph{RL Allocation.}
We evaluate whether programmatic exploration improves
RL allocation using two metrics.
\textit{RL success rate} averages the final success rates
of all subproblems assigned to RL.
This metric alone does not imply task success, as selected
subproblems may not contribute to a complete solution.
\textit{Environment steps} measures the total steps used
across all RL subproblems, normalized by the manual approach.
As shown in \tref{tab:rl-subproblems}, programmatic exploration
helps \methodname{} identify more tractable RL subproblems,
yielding higher RL success rates (\textbf{Q2}).
By targeting subproblems that require RL, \methodname{}
also uses $2.5$--$3.2\times$ fewer environment steps than Direct Agent.

\begin{figure}[!t]
    \centering
    \includegraphics[width=\columnwidth]{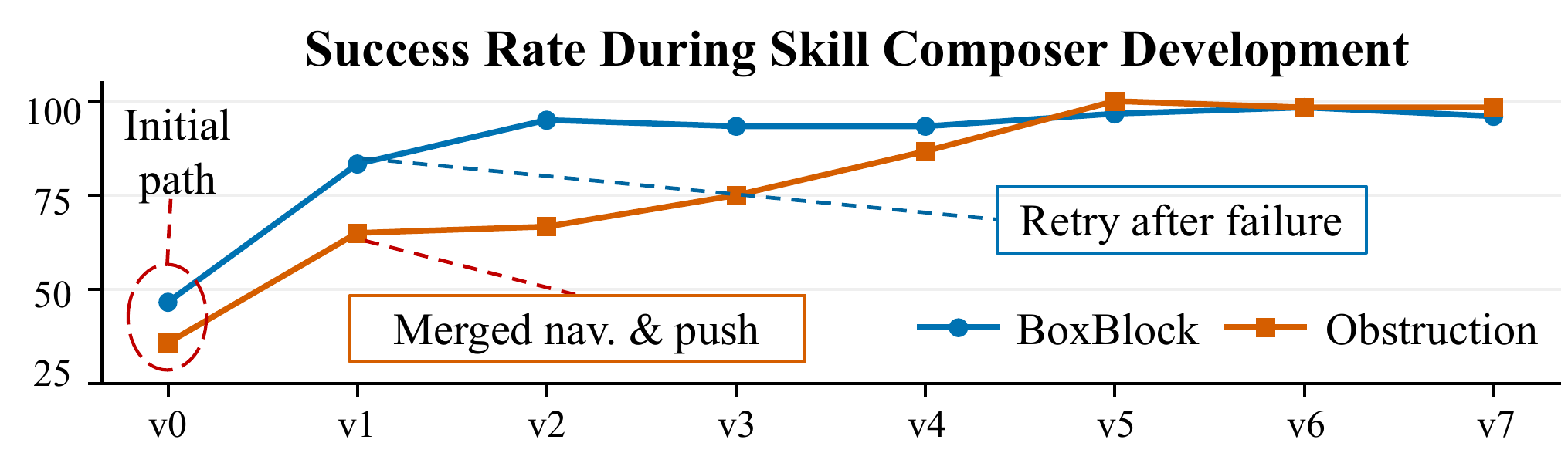}
    \caption{Success rate improves during composer agent development.}
    \label{fig:hill-climbing}
\end{figure}

\myparagraph{Skill Composer Refinement.}
We examine how the skill composer improves the initial
solution obtained from the connected skill graph.
In both tasks, initial success rates are below $50\%$
because of skill failures and poor transitions
(\fref{fig:hill-climbing}).
For BoxBlock, adding failure retries raises success
to nearly $80\%$.
For Obstruction, merging navigation and pushing into
a continuous walking skill reduces timeouts and execution overhead.
Further stress testing on increasingly challenging
configurations yields the final high-success solutions (\textbf{Q3}).

\subsection{Real Robot Results}
We evaluate preliminary sim-to-real transfer on Obstruction.
We denote full episode success as ``1.0'' and partial success (clearing obstruction only) as ``0.5''.
Following prior work~\cite{wang2026hmi}, we fine-tune the
policy for the agent-specified RL subproblem with domain randomization, before deployment on a Unitree G1.
As shown in \tref{tab:sim2real-results}, \methodname{}
achieves a higher average success rate than the manual solution over ten real-world episodes, primarily because
whole-body carrying is less reliable than pushing
in real-world execution.
The manual solution requires two carrying operations,
whereas \methodname{} requires only one, reducing failures (\textbf{Q4}).

\subsection{Planned Extensions}
We plan the following to strengthen \methodname{}:

\noindent\emph{Simulation.}
We will add two humanoid tasks: long-horizon floor cleaning
and box unloading.
These experiments will examine whether coding agents
consistently overestimate the supplied RL solver's capabilities
and whether \methodname{} remains effective when a task
requires multiple RL skills.

\noindent\emph{Real-world deployment.}
We will evaluate another sim-to-real task without motion capture,
using onboard perception and depth-based whole-body skills.

\section{Discussion}

\myparagraph{Limitations:}
Several limitations of \methodname{} remain.
First, \methodname{} depends on faithful simulation,
yet Real2Sim~\cite{ranawaka2026simfoundry} is not perfect in practice.
Second, it requires explicit goal specifications represented as programmatic functions.
How to infer these goals from ambiguous instructions remains an open question.
Finally, learning still takes tens of hours,
primarily due to training deep RL policies from scratch.
Future work can consider extending \methodname{} with residual RL on pre-trained foundation models.

\myparagraph{Conclusion:}
We presented \methodname{}, which uses programmatic
skill synthesis to explore an MDP graph and select
candidate bridge sub-MDPs for deep RL.
Preliminary experiments suggest that agents can
overestimate both the capabilities of deep RL solvers and the need to use them.
\methodname{} leverages execution evidence from programmatic
exploration to help agents revise their initial judgments
before committing to RL training.
We evaluated \methodname{} on two simulated long-horizon manipulation tasks across two embodiments, where it achieves higher success rates and efficiency than prior approaches.
We also demonstrated sim-to-real transfer of the hybrid
solution from \methodname{} for long-horizon loco-manipulation on a Unitree G1.
These results highlight programmatic exploration's dual
role in constructing solutions and guiding RL allocation.%
\section*{Acknowledgments}
The authors acknowledge the support of Fujitsu, under agreement number OSP00020653.
This work was supported by a hardware grant from Nvidia.
We also acknowledge a Princeton SEAS Innovation grant and support from  the NVIDIA
Academic Grant Program.
Matteo Merler has received funding from the European Union's Horizon Europe research and innovation program under ELLIOT, Grant Agreement No 101214398, and thanks the International Max Planck Research School for Intelligent Systems (IMPRS-IS) for support.
The authors would also like to express sincere gratitude to Zihan Wang (UC Berkeley), Prof. Guanya Shi (CMU), Jiashun Wang (Amazon), and Prof. Jiayuan Mao for their helpful discussions at the early stages of this work.
We finally would like to thank our two UniTree G1 robots for being reliable and robust after hundreds of failures and falls.
\bibliographystyle{IEEEtranN}
\bibliography{references}
\end{document}